\pdfoutput=1
\documentclass[conference]{IEEEtran}
\usepackage{times}

\usepackage[numbers,sort&compress]{natbib}
\usepackage{multicol,xcolor}
\usepackage{graphicx}
\usepackage{amsmath,amssymb}
\DeclareRobustCommand{\circnum}[1]{\raisebox{-0.45ex}{\setlength{\unitlength}{1ex}%
  \begin{picture}(2.6,2.6)\put(1.3,1.3){\circle{2.6}}\put(1.3,1.3){\makebox(0,0){\footnotesize #1}}\end{picture}}}
\usepackage[bookmarks=true]{hyperref}
\usepackage{bm}
\newcommand{\ba}{\bm{\alpha}}
\newif\ifreview
\reviewfalse

\newcommand{\papertitle}{Spinning Sidewinding: Gravity-Assisted Rolling for Rapid Snake Robot Locomotion}
\newcommand{\paperid}{} 

\ifreview
  \hypersetup{pdfauthor={}, pdftitle={\papertitle}, pdfsubject={},
              pdfkeywords={}, pdfcreator={}, pdfproducer={}}
\else
  \hypersetup{pdfauthor={Hangjun Liu, Xiyuan Wang, Grigoriy Blekherman, Baxi Chong},
              pdftitle={\papertitle},
              pdfsubject={},
              pdfkeywords={robotics}}
\fi

\begin{document}

\title{\papertitle}

\ifreview
  \author{Author Names Omitted for Anonymous Review. \paperid}
\else
  \author{\authorblockN{Hangjun Liu, Xiyuan Wang, Grigoriy Blekherman and Baxi Chong}}

\fi

\maketitle

\begin{abstract}
Snake robots can access confined, cluttered environments, but typically at the cost of reduced locomotion performance. To date, sidewinding remains one of the most reliable gaits for snake robot self-propulsion. However, sidewinding faces two challenges. First, sidewinding robots are still slow compared with other mobile robots (e.g., wheeled or legged robots). Second, sidewinding is energetically inefficient and cannot be scaled up for longer or heavier robots. These limitations largely restrict snake robots to inspection and make tasks such as load carrying difficult. We address these limitations by combining sidewinding with body rolling. Using geometric mechanics, we map coordinated changes in the robot’s three-dimensional shape to its body velocity and predict its motion in \(SE(3)\). This analysis reveals deformation patterns that couple gravity-assisted rotation about the robot’s longitudinal axis with large lateral displacements per cycle. We call this gait spinning sidewinding. Robot experiments validate the predicted rolling motion and show that spinning sidewinding nearly doubles the speed achieved by conventional sidewinding. This gait scales to longer, heavier robots with up to 28 joints, and we hypothesize the gait is also energy-efficient. These results establish gravity-assisted rolling as a mechanism for rapid snake robot locomotion that could extend the use of snake robots beyond inspection.

\end{abstract}

\IEEEpeerreviewmaketitle

\section{Introduction}

Snake robots are characterized by their elongated limbless body with highly redundant degrees of freedom (DoF), which make them particularly suitable for moving in confined spaces such as during search-and-rescue~\cite{snake-review2025}, and inspection~\cite{choset_ComplexPipe}. However, it is challenging to generate self-propulsion for locomotion by coordinating the multiple DoF of such robots.
To move in different environments, several gaits were developed for snake robots, such as slithering~\cite{transeth-3Dsnake--slither}, rolling~\cite{choset-model-gaits}, sidewinding and steerable sidewinding~\cite{astley2015orth-modulation}, and obstacle-aided locomotion~\cite{transeth-obstacle-snake}.

Among them, sidewinding is one of the most robust and widely used, enabling effective locomotion even on sandy or low-friction terrain~\cite{sw-minslip,chong2021frequency}.
Sidewinding of biological snakes as well as snake robots can be modeled as a superposition of a horizontal (yaw) and a vertical (pitch) traveling wave propagating along the body~\cite{astley2015orth-modulation,sw-minslip}. 
However, a major drawback of sidewinding is its relatively low locomotion speed~\cite{fan2026lineartwistingsw}, as previous literature reported a sidewinding displacement of approximately 0.4 body length per cycle (BL/c)~\cite{chong2021frequency,reconstruct-backbone} using sinusoidal joint-angle waves, which is substantially slower compared to other robots such as legged or wheeled robots. 

\begin{figure}
    \centering
    \includegraphics[width=\linewidth]{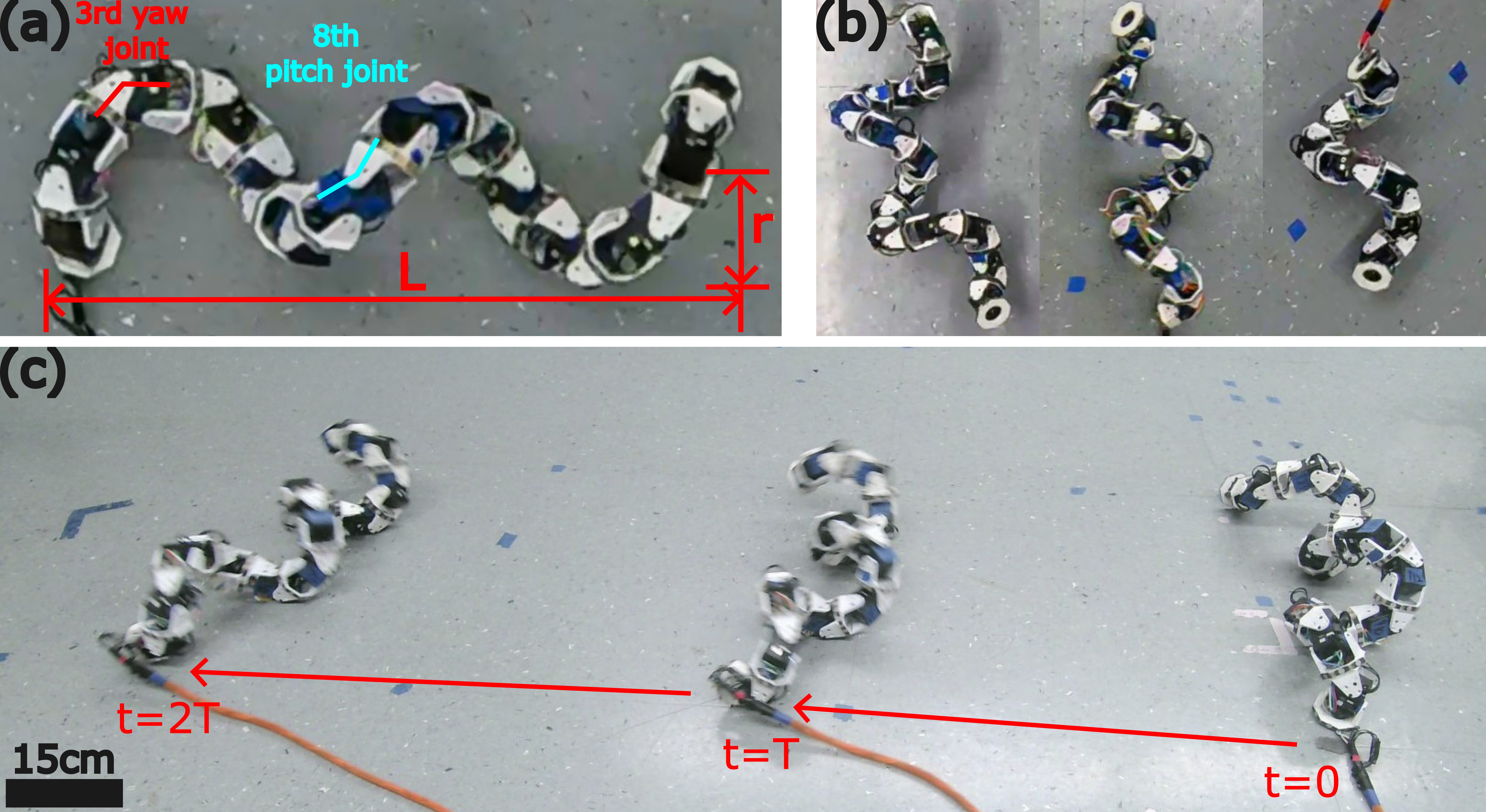}
   \caption{\textbf{Snapshots of the snake robot performing spinning-sidewinding (SPSW).}
   (a) The snake robot curled into helices of length $L$ and rolling radius $r$.
   (b) Images of the snake robot with 14, 11, and 8 modules.
  (c) The snake robot during a SPSW gait, with one yaw and one pitch joint, its configuration and position at the beginning of the gait, 1 cycle after the beginning, and 2 cycles after the beginning labeled.
   }

    \label{fig:snapshot}
    \vspace{-2em}
\end{figure}%

Another limitation is the scaling limit of sidewinding (i.e., sidewinding scales poorly for heavier robots), as Tingle et al.~\cite{tinge-sw-scale} reported that larger biological sidewinders are not faster since mass scales up much faster than muscle strength.
The scaling limit also prevents sidewinding snake robots from carrying external payload because body segments are periodically lifted from/placed onto the ground during locomotion, and this contact switching, as well as external load, can frequently overload the actuators~\cite{chenli-contact-feedback}, in addition to the constantly changing robot shape which cannot provide a stable load-carrying platform.

Some existing work developed specialized robots to address some of those challenges, which might lose the generalizability of snake robots.
Kojouharov et al.~\cite{compliant-sw} built a cable-driven snake robot capable of anisotropic compliance, which reduced the cost of transport (CoT), hence the energy consumption, of sidewinding, but at the cost of slower sidewinding speed ($\approx$8\% drop from its max sidewinding speed). Miki et al.~\cite{tanaka-opposinghelix-payload} developed an opposing helix gait to allow a 40-joint snake robot to carry a cylindrical payload off the ground during locomotion, but this gait requires a very long ($\approx2.8$m) robot with power actuators.
More recent literature such as Fan and Ren~\cite{fan2026lineartwistingsw,Fan-twist-snake-mp} reported a ``rolling/twisting sidewinding'' locomotion gait for snake robots with an additional roll joint in each module, which combines axial rotation and lateral translation by coordinating twist along the robot length, distributing motor load along the body and significantly increasing speed.
However, the proposed gait in~\cite{fan2026lineartwistingsw,Fan-twist-snake-mp} requires a roll joint in each robot module. This additional joint increases the mechanical complexity of the robot and makes their gait less generalizable.

Motivated by these limitations, we develop a framework to (1) substantially increase locomotion speed, (2) scale gaits to larger robots, (3) improve locomotion efficiency, and (4) accommodate different environments and tasks without changing robot morphology.
Specifically, we take inspiration from the rolling gait documented in~\cite{choset-chain-fitting-gaits,choset-model-gaits}, in which coordinated yaw and pitch oscillations roll the robot about its longitudinal axis. We develop a geometric mechanics model to predict and optimize this rolling behavior. Our comparative theoretical and experimental results show that, as the robot changes shape, gravity exerts a torque that rolls the body toward a succession of stable configurations to drive the rolling. Applying this analysis to sidewinding, we identify a gait in which the robot simultaneously rolls about its longitudinal axis and sidewinds. We call this gait spinning sidewinding. In experiments, the robot travels \(81.7 \pm 8\) cm per cycle (approximately 0.79 body lengths) and achieves speeds up to 100\% higher than pure sidewinding and 479\% higher than pure rolling. The gait also scales to longer, heavier robots with up to 28 joints:
at a fixed cycle frequency, absolute speed increases linearly with body length. The ability to propel heavier robots suggests that spinning sidewinding may also support load carrying.
\section{Related Work}


\subsection{Sidewinding and its Variants}
Sidewinding of biological snakes can be described as a superposition of a horizontal (yaw) and a vertical (pitch) traveling wave propagating along the body~\cite{chong2021frequency,chong2022general}. When implemented on an elongated robot consists of alternating yaw (lateral) and pitch (vertical) joints (Fig.~1), this pair of traveling wave can be realized by the following expression:
\begin{align}\label{eq:sidewind}
    & \alpha_{y}(t,i) = A_{y}\sin{(\omega t + 2\pi i\frac{n_{y}}{N} + \Delta d)} \nonumber \\
    & \alpha_{p}(t,i) = A_{p}\sin{(\omega t + 2\pi i\frac{n_{p}}{N})}
\end{align}

\noindent where $\alpha_{y}(t,i)$ and $\alpha_{p}(t,i)$ denote the $i$-th yaw (lateral) and pitch (vertical) joint angles at time $t$, respectively, $A_{y}$ and $A_{p}$ are the yaw and pitch amplitude respectively, $\omega$ is the temporal frequency, $n_{y}$ and $n_{p}$ are the number of horizontal and vertical body waves (body frequency) along the robot respectively, $N$ is the number of yaw/pitch joints of the robot, and $\Delta d$ is the phase offset between the two body waves.
Notice that when $n_{y}=n_{p}=0$ and $\Delta d = -\frac{\pi}{2}$, this set of equations becomes the following:
\begin{align}\label{eq:roll}
    \alpha_{y}(t,i) = A_{y}\sin{\omega t}, \ \ 
    \alpha_{p}(t,i) = A_{p}\cos{\omega t} 
\end{align}

\noindent which will produce the rolling arc gait documented in~\cite{choset-chain-fitting-gaits,choset-model-gaits}, where the snake robot form an arc and roll laterally. 


\subsection{Cost of Transport (CoT)}

Ariizumi and Matsuno~\cite{dynamics-snake-gaits} investigated the dynamics and energy efficiency of three robot gaits including sidewinding, where energy efficiency is defined by the net displacement divided by the energy consumed. Ariizumi and Matsuno~\cite{dynamics-snake-gaits} reported an inverse relationship between energy efficiency and locomotion speed, demonstrating the tradeoff between energy cost and speed for some snake robot gaits like the conventional sidewinding. Kojouharov et al.~\cite{compliant-sw} reported a cable-driven snake robot allowing bidirectional body compliance, and observed that increasing the generalized compliance up to a certain extent consistently reduce the mechanical cost of transport for sidewinding with a local minima of $\approx2$. We hypothesize that our proposed spinning-sidewinding gait will have lower Cost of Transport than conventional sidewinding because of the significant improvement in speed, and since spinning-sidewinding originate from the sidewinding gait equation, we assume the energy consumption of these two gaits are similar, and we will verify this with our experiments.



\vspace{-0.5em}
\section{Robot Settings}

Our robot is constructed by a chain of fourteen Dynamixel 2XL430-W250T servomotors, each motor contains two output shafts with their axes of rotation mutually orthogonal. Each output shaft (joint) has a stall torque of 1.4\,N\,m and all joints are labeled from 1 to 28, where odd number joints are yaw (lateral) joints and even number joints are pitch (vertical) joints.
The consecutive shafts of neighboring motors are connected by 3D-printed links (for example, shaft 2 to shaft 3 and shaft 4 to shaft 5) and construct the main body of the robot, with head and tail links mounted to joint 28 and joint 1, respectively. All 14 motors of the robot are divided into 3 independent chains, and each chain is powered by a 12V DC power supply.




\begin{figure}
    \centering
    \includegraphics[width=\linewidth]{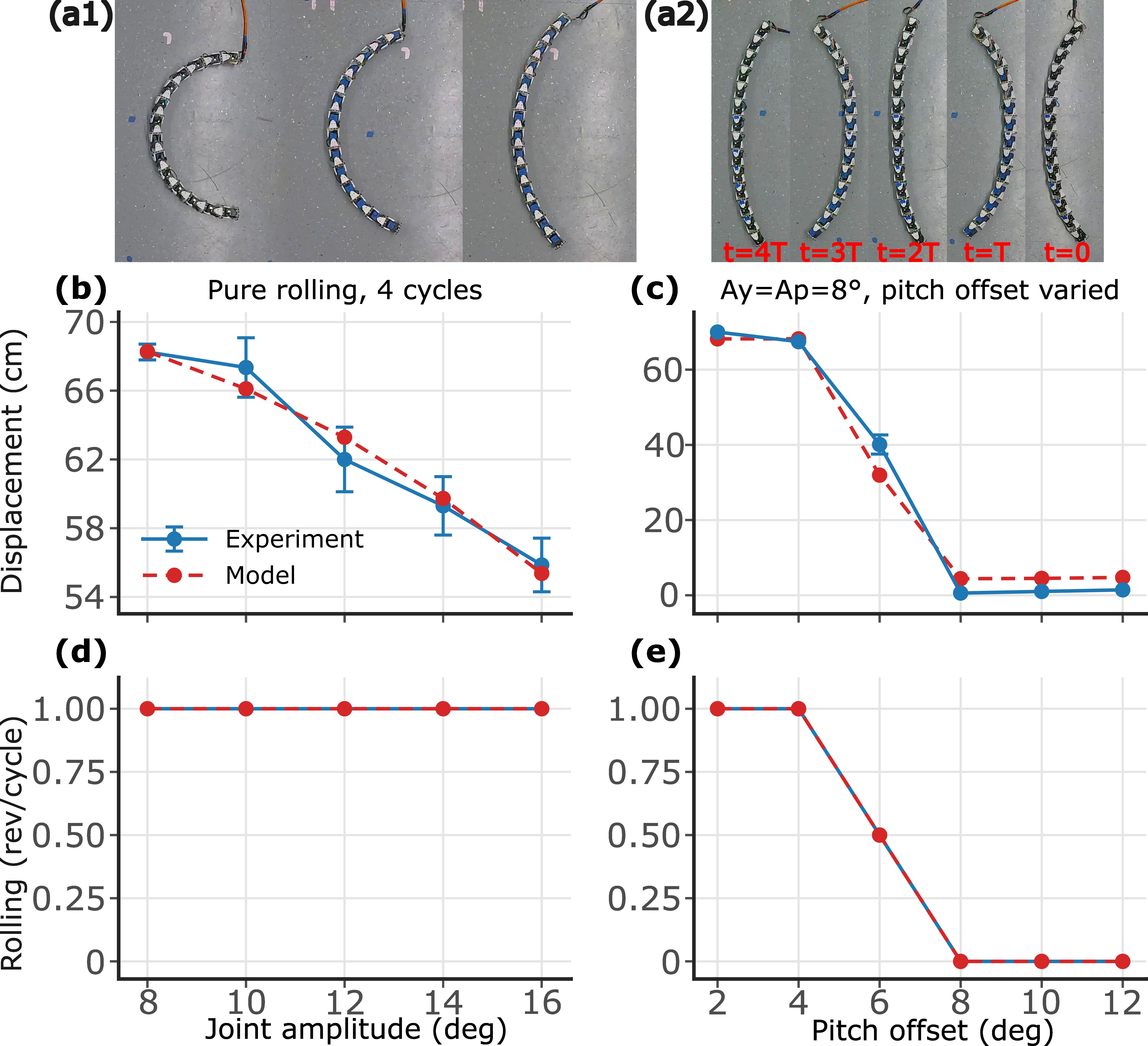}
   \caption
   {
   \textbf{Snake robot rolling: displacement and axial rotation in 4 gait cycles.}
    (a1) Images of robot rolling with different amplitudes $A_{y}=A_{p}$. From left to right: $16^\circ$, $12^\circ$, $8^\circ$.
    (a2) Robot configuration at the end of each cycle during rolling with $6^\circ$ of pitch amplitude offset.
    (b) Rolling displacement of the robot with different joint amplitudes.
    (c) Rolling displacement of the robot with different amounts of pitch amplitude offset,  $A_y = A_p = 8^\circ$.
    (d) Axial rotation per cycle of the robot with different joint amplitudes.
    (e) Axial rotation per cycle of the robot with different amounts of pitch amplitude offset.
    Blue: experiment; red: model prediction.
  }

    \label{fig:roll}
    \vspace{-2em}
\end{figure}%



\begin{figure}
    \centering
    \includegraphics[width=\linewidth]{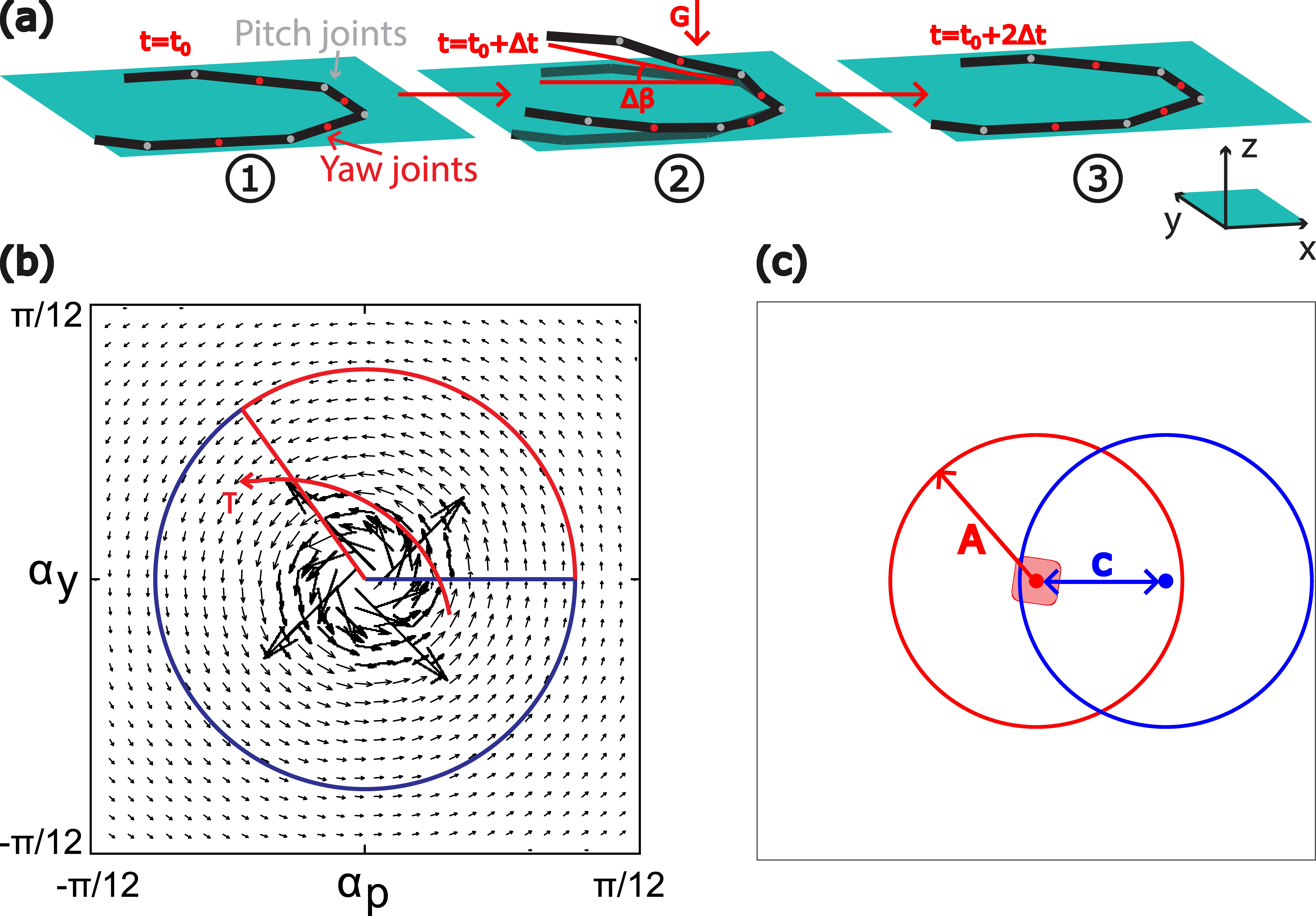}
   \caption{\textbf{Snake robot rolling as a gravity-induced locomotion, and its geometric mechanics (GM).} 
    (a) During rolling, the snake robot forms an arc, with only 2 statically stable configuration. Without gravity, joint actuation would cause the robot to pitch up by $\Delta\beta$ as seen in \circnum{2}. Gravity will keep the robot at its current stable configuration (see \circnum{3}) and convert joint actuation into lateral rolling.
    (b) The vector field of robot rolling in the shape space $\alpha_{y}$ and $\alpha_{p}$ and the rolling gait from Eq.(\ref{eq:roll}) can be represented by a circular gait in this shape space.
    (c) The height function of robot rolling in the same shape space in (b). The red circle represents a rolling gait described by Eq.(\ref{eq:roll}) with $A_{y}=A_{p}=A$. Adding a constant offset c to  $\alpha_{p}(t,i)$ in Eq.(\ref{eq:roll}) is equivalent to shifting the red circle in the shape space by c (to the blue circle).
    }

    \label{fig:gm-roll}
    \vspace{-2em}
\end{figure}%

\vspace{-0.5em}

\section{Results}
\subsection{Geometric Mechanics (GM) for Snake Robot Rolling}

We first consider the conventional rolling gaits (Eq.~2), in which all yaw joints share the same joint angle, denoted by $\alpha_1$, and all pitch joints share the same joint angle, denoted by $\alpha_2$. Thus, the shape of the robot is uniquely determined by the shape vector $\ba = (\alpha_1, \alpha_2)^T$. In the geometric regime, where inertial effects are negligible, the equations of motion reduce to the kinematic reconstruction equation $\xi = A(\ba)\dot{\ba}$, where $\xi$ is the body velocity of the robot expressed in the body frame attached to the center link, and $A(\ba)$ is the local connection matrix that maps shape velocities to body velocities. Here, we focus exclusively on the rolling component of $\xi$, corresponding to rotation about the longitudinal axis of the center link.

We show that, although the robot is constructed in three dimensions, any configuration in the shape space $\ba = (\alpha_1, \alpha_2)^T$ can be well approximated by a planar configuration\footnote{More precisely, the yaw joints and pitch joints can each be fitted to a separate plane. However, the two planes are nearly coincident, allowing their differences to be neglected in our analysis.}. 

Now consider an infinitesimal change in the shape vector $\ba$. In the absence of gravity-induced body rotation, this shape change would reorient the plane of the robot relative to the center-link frame, resulting in an angular deviation $\Delta\beta$ from the horizontal plane (Fig.\ref{fig:gm-roll}a). Under gravity, however, the robot tends to restore its planar configuration to be parallel to the ground. This requires a compensatory body roll $\xi$ of magnitude $\Delta\beta$. Thus, by quantifying the infinitesimal change in the orientation of the robot plane induced by shape deformation, we can establish a mapping from shape velocities to body rolling velocity, thereby constructing the rolling component of the local connection matrix $A(\ba)$.

The rolling component of the local connection $A(\ba)$ can be visualized as a vector field in the shape space (Fig.\ref{fig:gm-roll}b). For any gait, represented by a closed path in the shape space, the net body rotation over one gait cycle can be calculated as the line integral of the vector field along the path. According to Stokes' theorem, this line integral can equivalently be expressed as an area integral of the curl of the vector field over the region enclosed by the gait. We thus compute the curl of the vector field (Fig.\ref{fig:gm-roll}c), which we refer to as the height function. Remarkably, the height function exhibits a singularity at the origin and is approximately zero elsewhere. Consequently, any closed path that encircles the origin once produces a net body rotation of $2\pi$, independent of the detailed geometry of the path, with the direction of rotation determined by the direction in which the path is traversed.

\subsection{Friction Model and Validation for Snake Robot Rolling}
To predict the displacement from the rolling, we construct a quasi-static friction model. In the rolling gait Eq.\eqref{eq:roll}, the body forms a planar arc of half-angle $\Phi = NA_y/2$. Each module rolls about its own axis at the temporal frequency $\omega$, so its contact point slips with velocity
\begin{equation}
  \mathbf{v}_i = u\,\hat{\mathbf{x}} - r\omega\,\hat{\mathbf{n}}_i, \qquad \hat{\mathbf{n}}_i = [\cos\phi_i,\ \sin\phi_i]^{\top},
  \label{eq:slip}
\end{equation}
where $u$ is the body speed along the axis of symmetry $\hat{\mathbf{x}}$, $r$ the effective rolling radius, and $\phi_i = (2i-1-N)\Phi/N$ the rolling direction of module $i$. Assuming Coulomb friction with equal load on every module, the force balance along $\hat{\mathbf{x}}$ gives
\begin{equation}
  \sum_{i=1}^{N} \frac{\tilde{u}-\cos\phi_i}{\sqrt{\tilde{u}^{2}-2\tilde{u}\cos\phi_i+1}} = 0, \qquad \tilde{u} = \frac{u}{r\omega},
  \label{eq:balance}
\end{equation}
so the speed ratio $\tilde{u}$ depends only on the body shape. 

The model reproduces the displacement at different joint amplitudes and pitch shifts (RMSE $0.84$\,cm and $4.08$\,cm, respectively; Fig.~\ref{fig:roll}(b,\,c)) and the axial rotation per cycle in all tested cases (Fig.~\ref{fig:roll}(d,\,e)).

\subsection{Spinning Sidewinding: Rolling with Greater Radius}
In Eq.~\ref{eq:balance}, the speed scale for pure rolling is \(r\omega\), where the geometry of each module fixes the rolling radius \(r\). To increase displacement per cycle, we consider how the robot can form a larger effective rolling radius by changing its body shape. 

When \(n_y=n_p=n\neq 0\) and \(A_y=A_p=A\), the robot can form a curved helix of radius \(r(A,n)\), where \(n\) is the number of waves along the body and \(A\) is the joint oscillation amplitude. The links in contact with the ground form an arc, much like the body does during pure rolling. As the shape changes, gravity rolls the robot toward successive stable configurations. In this case, the helical body shape provides a larger effective rolling radius, allowing the robot to travel farther laterally for a given roll angle and thus achieve higher speeds at the same gait frequency.

We test this prediction in robot experiments. At a joint amplitude of \(A = 1.1\,\mathrm{rad}\) and a wave number of \(n = 0.9\), the robot forms a curved helix with a radius of approximately \(6\,\mathrm{cm}\). At any instant, three to four links contact the ground and together define a virtual arc. As the body changes shape, this arc rolls with an effective radius of approximately \(6\,\mathrm{cm}\), allowing the robot to travel farther laterally per cycle than it does during pure rolling. Because the robot simultaneously spins about its longitudinal axis and sidewinds, we call this gait spinning sidewinding.

\subsection{Spinning Sidewinding and Sidewinding}

Spinning sidewinding occurs at gait parameters close to those for conventional sidewinding. To distinguish the two gaits, we systematically varied the joint amplitude \(A\) from \(0.5\) to \(1.2\,\mathrm{rad}\) and the body wave number \(n\) from \(0.5\) to \(1.5\). For each parameter combination, we conducted five trials, measured the displacement magnitude per cycle, and classified the observed locomotion mode.

We observe that our snake robot mostly exhibits spinning-sidewinding for amplitudes $\geq1.1$ and body frequencies $\geq0.8$, sidewinding for amplitudes $\leq1.0$ and body frequencies $\geq0.9$, and mostly rolling for other combinations within the parameter space, where the robot motion is dominated by axial rotation with significantly lower magnitude of translation. The results are shown in Fig.~\ref{fig:sweep}.

\subsection{Scaling Law }
\begin{figure}
    \centering
    \includegraphics[width=\linewidth]{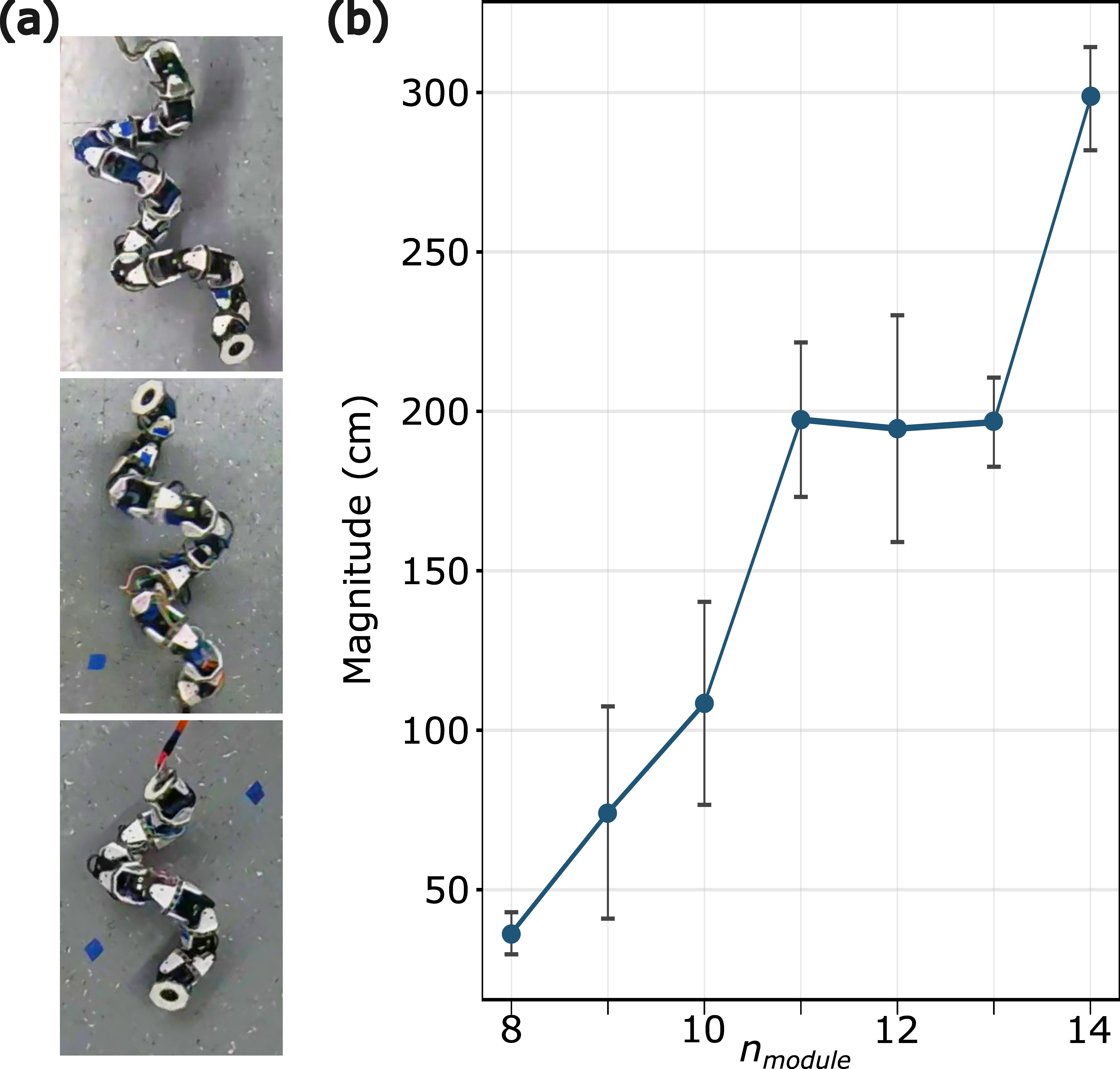}
   \caption{\textbf{Displacement performance of the snake robot with different number of modules.} 
    (a) From top to bottom: snake robot with 14, 11, and 8 modules respectively during locomotion.
    (b) The absolute displacement in cm of the robot in 4 gait cycles with different module counts.}

    \label{fig:njoint-disp}
\end{figure}

\begin{figure}
    \centering
    \includegraphics[width=\linewidth]{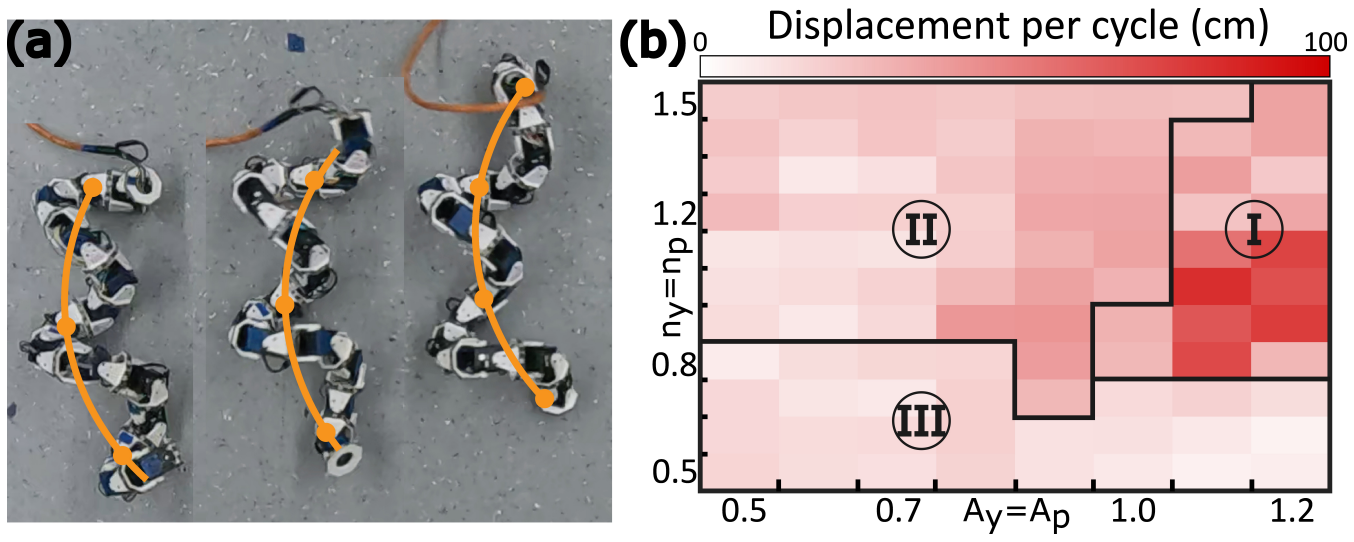}
   \caption{\textbf{Robot locomotion modes within the parameter space of joint amplitude $A_{y}=A_{p}$ and body frequency $n_{y}=n_{p}$.} 
   (a) The robot during spinning-sidewinding, with joints contacting the ground marked by the yellow dots. These contact points define a virtual arc marked in yellow.
    (b) The heatmap displays the robot's mean displacement in cm/cycle for each parameter combination. We observe three locomotion modes within this parameter space, with the black solid line as their boundaries. \textbf{I:} spinning-sidewinding. \textbf{II:} sidewinding. \textbf{III:} rolling.
    }

    \label{fig:sweep}
    \vspace{-2em}
\end{figure}

To quantify how the number of modules affects the displacement performance of the snake robot, we fixed the gait parameters and measured the displacement magnitude of the robot as we gradually decrease its module/motor number from 14 until the robot cannot generate effective locomotion (i.e., the robot moves virtually in-place). We use $A_{y}=A_{p}=1.1156$ rad and $n_{y}=n_{p}=0.9333$ for our spinning-sidewinding gait described in Eq.(~\ref{eq:sidewind}) based on our optimization iterations maximizing the spinning-sidewinding displacement. Empirical results in Fig.~\ref{fig:njoint-disp} demonstrate that the robot displacement magnitude increases in a linear trend as the number of joints increases from 8 to 14.


\subsection{Planned Cost of Transport (CoT) Measurement}
We will empirically measure the CoT of different robot locomotion modes based on the power consumed by each chain of motors. We will use an INA228 power monitor breakout to measure the voltage and current of each motor chain during locomotion. With the voltage and current data we can calculate the power at each timestep, and integrating the power of all timesteps will yield E, the energy consumed by the robot during locomotion. Then we can calculate the CoT of that particular trial.



\section{Discussion and Conclusion}
\label{sec:conclusion}

We used geometric mechanics to model snake robot rolling and to design a gait that combines rolling with sidewinding. In spinning sidewinding, the robot forms a curved helix that increases its effective rolling radius, yielding nearly twice the displacement per cycle reported for conventional sidewinding in~\cite{chong2021frequency}. A sweep over joint amplitude and body wave number identified three locomotion regimes: rolling, conventional sidewinding, and spinning sidewinding. Within the tested range, spinning sidewinding occurred primarily at larger amplitudes and higher body wave numbers. The gait also scaled to longer robots with up to 28 joints.

The dependence of the effective rolling radius on body shape gives the snake robot a capability analogous to that of a wheeled robot with an adjustable wheel diameter. The same hardware can adopt a larger rolling radius to increase displacement per cycle or a more compact shape when clearance is limited. A feedback controller could adjust joint amplitude and wave number in response to terrain geometry or measured slip, allowing the robot to tune its rolling radius or switch locomotion modes as conditions change.

Spinning sidewinding also offers a possible approach to payload transport. The interior of the helix provides space for a payload; and gravity assists rotation as the robot deforms toward successive stable configurations. Because a payload shifts the center of mass and changes the gravitational torque about the ground contacts, its placement could help sustain or impede rolling. Experiments that vary payload mass and position would establish how much load the gait can carry while maintaining effective locomotion.

Finally, at higher gait frequencies, the robot may retain angular momentum between successive contact transitions. If it can carry that momentum through the cycle, it may require less actuator work to repeatedly accelerate the body. The net energy benefit will depend on the work required to reshape the body and on losses from slip and contact transitions. Measuring cost of transport across gait frequencies and payloads would test whether these effects give spinning sidewinding an energetic advantage over conventional sidewinding and pure rolling.



\end{document}